# TED-Fuse: Tri-Expert Dynamic Evidential Fusion for Carotid Ultrasound Stroke Risk Stratification

Chung-Ming Lo, *Member*, IEEE, and Peng-Hsiang Hung

**Abstract—Carotid ultrasound enables non-invasive, vessel-specific assessment to support stroke-risk evaluation and treatment planning, motivating an image-level analysis in which each record represents an examined vessel at a defined anatomical site. Different sides and arterial segments can present distinct local findings and therefore warrant separate clinical assessment. However, clinically relevant evidence is distributed across heterogeneous imaging, anatomical, and demographic sources. We propose tri-expert dynamic evidential fusion (TED-Fuse), a five-modality framework integrating vessel morphology, Doppler spectrum, carotid position, sex, and age. TED-Fuse contains three complementary token-level experts: the intra expert for within-modality attention, the cross expert for attention to tokens from the other modalities, and the route expert for selective token pooling. Expert features are mapped to class belief and uncertainty. A conflict gate inspired by Dempster–Shafer theory (DST) permits probability averaging or multiplicative feature fusion. In the five-fold experiment, the proposed TED-Fuse model achieved an accuracy of 0.9495, sensitivity of 0.9716, specificity of 0.9275, and AUC of 0.9786. Compared with the intra expert, the cross expert, and the route expert, respectively, TED-Fuse showed higher accuracy ($p < 0.001$, $p = 0.001$, and $p = 0.007$) and AUC ($p = 0.008$, $p = 0.010$, and $p = 0.016$) in two-sided fold-paired t-tests. The framework provides a technically motivated basis for conflict-aware multimodal carotid ultrasound risk stratification.**

## I. INTRODUCTION

Stroke can cause death, persistent neurological disability, and loss of independent living, making prevention and timely vascular assessment important clinical priorities [1]. Clinical assessment of carotid disease combines symptoms and vascular risk factors with vessel-specific imaging [2]. B-mode ultrasound depicts the vessel wall, lumen, and plaque, whereas color and spectral Doppler provide complementary information about flow distribution, velocity, and waveform characteristics. Doppler is therefore valuable for assessing hemodynamic abnormalities beyond the information conveyed by anatomical appearance alone. Different sides and arterial segments may warrant separate clinical judgments, while morphology, Doppler findings, anatomical position, sex, and age provide complementary context. Integrating these heterogeneous observations could support vessel-level assessment.

Computational approaches to carotid risk assessment broadly follow two directions: image-centered models learn discriminative features from ultrasound [3], while multimodal models combine imaging or derived vascular markers with clinical variables [4]–[6]. The former prioritize local imaging evidence; the latter incorporate context through feature interaction, distillation, or ensemble prediction. For the present five-input task, however, the interaction among information sources remains a separate modeling challenge even as more information becomes available. A representation effective for one record may overlook useful modality-specific detail in another, and adjusting evidence weights differs from choosing the appropriate fusion operation. The high-level challenge is to preserve complementary evidence while allowing its combination to reflect sample-dependent disagreement.

This exposes a central gap: the model must learn interactions across heterogeneous inputs without collapsing all evidence into a single representation or assuming that one fusion operation suits every record. Our key insight is to separate complementary representation learning from the decision about how expert outputs are combined. We therefore propose tri-expert dynamic evidential fusion (TED-Fuse), which maintains modality-preserving, pairwise-interacting, and selectively reconstructing experts, then uses their evidential disagreement to select probability-level or multiplicative feature fusion using a conflict threshold. Reconstruction and projection-diversity regularization support complementary expert learning. This design targets the gap at the coordinated architecture-and-policy level.

TED-Fuse makes three technical contributions:

- Five-modality tokenization (FMT) and complementary expert perspectives (CEP): FMT represents vessel images, Doppler spectra, arterial position, sex, and age as tokens of matching dimensions. CEP uses this format to preserve within-modality relationships in the intra expert while allowing each modality to query the other four in the cross expert. The fusion module thus receives both a modality-specific view and a view conditioned on the other inputs.

This work was supported in part by the National Science and Technology Council (NSTC 112-2221-E-A49-188-MY3) and Mackay Memorial Hospital (MMH-106-150) for financially supporting this study. (Corresponding author: P.H. Hung)

C. M. Lo is with the Institute of Artificial Intelligence Innovation, Industry Academia Innovation School, National Yang Ming Chiao Tung University, Hsinchu, Taiwan (e-mail: buddylo@nycu.edu.tw).

P.H. Hung is with the Department of Radiology, Mackay Memorial Hospital, Taipei, Taiwan (e-mail: sacbusec175@gmail.com)

- Selective token pooling in the CEP route expert: Unlike the intra expert and the cross expert, which average all tokens within each modality, the route expert pools only tokens that pass a score threshold. If none passes, it retains the highest-scoring token. This allows individual tokens to be excluded without removing an entire modality from the vessel-level representation.
- Conflict-guided fusion through evidential representation (ER) and dynamic fusion (DF): ER distinguishes class-specific support from uncommitted mass. DF compares the resulting conflict score with a fixed threshold to choose between averaging expert probabilities and classifying the product of their projected features. The gate therefore selects the level at which the experts are combined, rather than merely adjusting their weights within a single fusion rule.

## II. RELATED WORK

Recent carotid learning methods extend from image-centered prediction to joint imaging–clinical modeling. Doppler-feature learning provides an image-based route to stroke-risk classification [3], while image–clinical integration, vascular-marker ensembles, and segmentation-guided distillation broaden the available context [4]–[6]. Their prediction targets include stroke risk in hypertensive patients [4], longitudinal atherosclerosis and vascular age [5], and patient survival [6]. More recently, a scale-adaptive frequency-enhanced neural network proposed combining wavelet-derived frequency representations for carotid ultrasound stroke evaluation and includes cross-center testing [7]. These studies advance image representation or imaging–clinical integration, but their endpoints, inputs, and validation settings differ from the present study-defined vessel-record task. TED-Fuse instead explicitly represents paired vessel and spectral Doppler images, anatomical position, sex, and age as five inputs and combines three complementary expert representations.

Multimodal representation learning seeks to retain information unique to each source while exposing useful shared structure. Previous literature concatenated deep-image and vision–language model embeddings to recognize carotid artery segments [8], demonstrating complementary image representations for anatomical identification rather than stroke-risk prediction. In a different stroke-imaging task, convolutional and vision-transformer features were fused from non-contrast CT to detect hemorrhagic transformation [9]; its imaging modality and outcome differ from those evaluated here. Other recent approaches use modality-specific/shared feature learning and segmentation-guided contrastive distillation [6], or masked cross-modal feature reconstruction for incomplete multimodal brain tumor segmentation [10]. These approaches address complementary representation, task-relevant transfer, or unavailable-modality recovery. In contrast to a single concatenated representation, TED-Fuse retains three parallel intra, cross, and route experts for the same five inputs and combines their common-space features using a conflict-gated fusion architecture. Its contribution is this task-specific coordination of alternative interaction patterns and expert-level fusion, rather than the first use of feature fusion or masked reconstruction.

Evidential fusion represents predictive support and uncertainty explicitly, allowing information sources to contribute according to their reliability rather than being treated equally. Recent multimodal medical-image research incorporates learned reliability into evidence combination [11], highlighting the importance of accounting for differences in source quality. However, source reliability and agreement among complementary representations describe different aspects of the fusion problem: reliable sources may still provide conflicting evidence. This distinction motivates considering expert agreement when determining how heterogeneous information is combined. Unlike reliability-discounted evidence combination [11], TED-Fuse treats agreement among complementary experts as a basis for conflict-aware fusion, linking the representation framework to the fusion strategy.

## III. MATERIALS AND METHODS

### *A. Doppler Ultrasound Data and Cohort*

The dataset comprises 1,485 vessel image records from 145 patients. At the patient level, 79 patients have negative labels and 66 have positive labels; the cohort includes 92 male and 53 female patients. The mean age is $70.92 \pm 13.15$ years (mean $\pm$ SD; range, 35–97 years). Each vessel-examination record combines a vessel image and its paired spectral Doppler image with anatomical position, sex, and age. The evaluation uses five-fold cross-validation at the vessel-record level, with 297 records in each fold.

The five inputs provide complementary information for vessel-level stroke-risk assessment. The vessel image supplies structural context, including visible lumen narrowing, vessel-wall appearance, and plaque morphology. The spectral Doppler image adds hemodynamic context through the flow-velocity waveform over the cardiac cycle, including systolic and diastolic flow patterns and spectral broadening. These are potentially informative image features rather than separately measured velocity indices supplied to the model. Anatomical position identifies the examined side and arterial segment, allowing morphology and flow to be interpreted against site-appropriate expectations and assessment criteria rather than treating all vessels as interchangeable [12]. Sex provides demographic context for sex-related patterns of stroke risk, while age contextualizes the increasing risk associated with aging [1]. Together, vessel and spectral images describe local structure and flow, position locates those findings within the vascular system, and sex and age provide patient-level context. Fig. 1 illustrates the examples in the cohort. Panel (a) shows a positive example and panel (b) is a negative example.

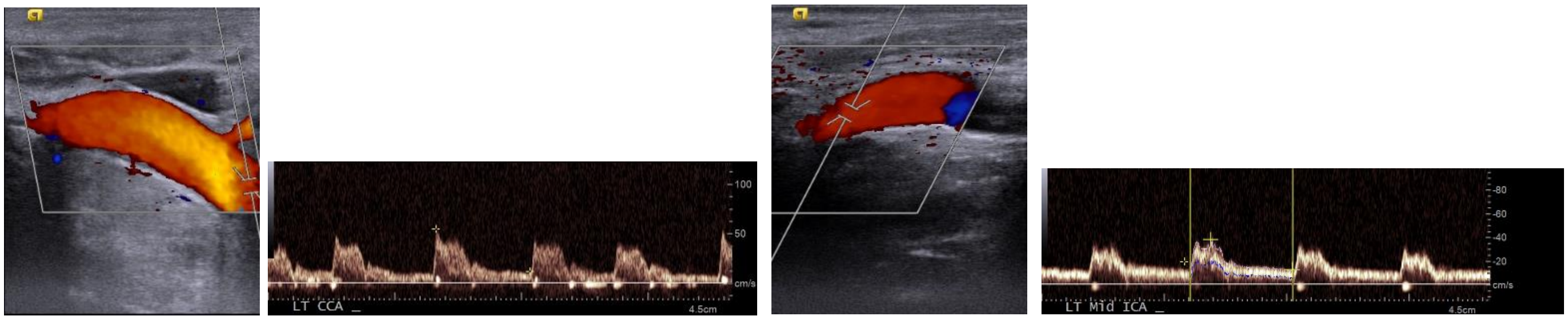

(a) (b)

Fig. 1 A stroke and a normal cases. (a) The positive case is an 82-year-old female imaged at the CCA (b) The negative case is a 63-year-old male imaged at the ICA

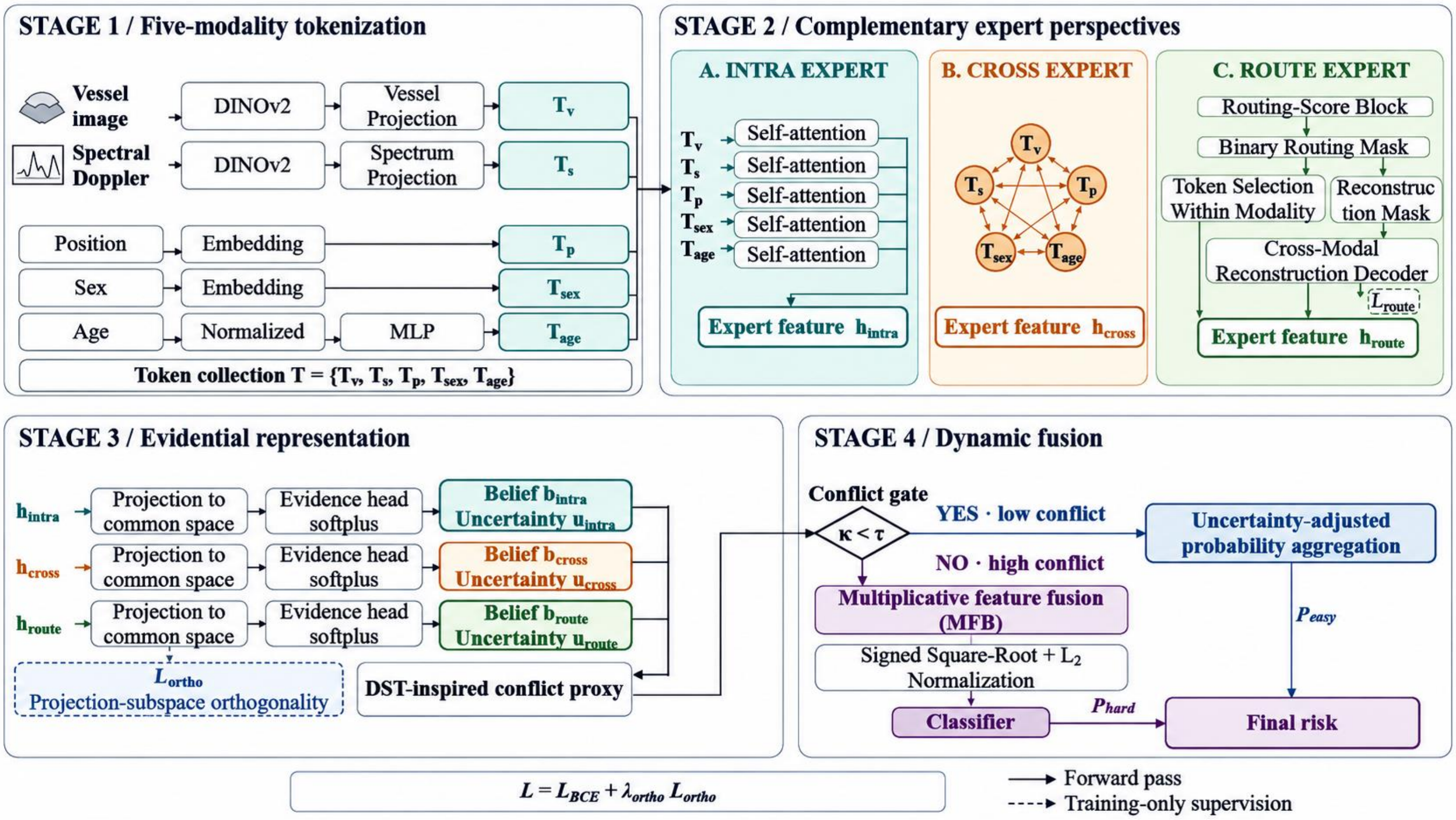

**Fig. 2.** Overall architecture of TED-Fuse. Stage 1: Five-Modality Tokenization (FMT); Stage 2: Complementary Expert Perspectives (CEP); Stage 3: Evidential Representation (ER); Stage 4: Dynamic Fusion (DF).

## *B. TED-Fuse*

Fig. 2 separates two design decisions: how to represent the five inputs from a vessel examination, and how to combine the resulting expert representations into one score. Stages 1 and 2 address the first decision. Each expert constructs tokens of the same shape (Stage 1) but processes them differently (Stage 2), so the model can retain a modality-specific view alongside views that mix modalities or select tokens. Stages 3 and 4 address the second decision. Stage 3 expresses the three expert outputs as class evidence on a common scale and quantifies their conflict. Stage 4 uses that conflict to choose whether to average class probabilities or combine projected features before classification.

### *1) Stage 1: Five-Modality Tokenization (FMT)*

Stage 1 maps the five inputs to a common feature dimension while keeping their representations separate. Within each expert, the feature vector for modality m depends only on its own input $x_m$:

$$h_m = P_m(f_m(x_m)). \quad (1)$$

Here, $f_m$ denotes the modality-specific encoder. Separate frozen DINOv2-B/14 encoders [13] produce 768-dimensional descriptors for the vessel and spectral Doppler images. Categorical embeddings encode arterial position and sex, and a two-layer network with a ReLU activation encodes standardized age. Each modality has its own affine projection $P_m$. Although the encoder outputs differ in length, every projection produces a vector $h_m$ of length 4d. Each vector is then reshaped separately:

$$T_m = \mathrm{reshape}(h_m, 4, d). \quad (2)$$

Each row of $T_m$ is one token of width d. With the default $d = 128$, each 512-dimensional vector becomes four 128-dimensional tokens. The result is five distinct token groups of identical shape. Stage 2 can therefore process each group separately or use one group to query the others, without requiring an image location to correspond to a particular metadata value.

### *2) Stage 2: Complementary Expert Perspectives (CEP)*

Stage 2 applies three parallel operations to the Stage 1 tokens. The intra expert preserves within-modality structure; the cross expert lets each modality query the other four; the route expert restricts pooling to selected tokens within each modality. Each expert returns one vector of the same width. Stage 3 can therefore compare evidence derived from different patterns of interaction without requiring the experts to attend to the same tokens.

Intra expert: Each expert first processes the four tokens of each modality with its own within-modality encoder. For one modality, the two residual updates are

$$A = T + \mathrm{MHA}(\mathrm{LN}_1(T), \mathrm{LN}_1(T), \mathrm{LN}_1(T)),$$

$$H = A + \mathrm{FFN}(\mathrm{LN}_2(A)). \quad (3)$$

Here, $T$ contains the four tokens of one modality. $\mathrm{LN}_1$ and $\mathrm{LN}_2$ are distinct layer-normalization layers. Multihead self-attention (MHA) uses the same normalized tokens as queries, keys, and values; its output is added to $T$ to obtain $A$. A two-layer feed-forward network (FFN) with GELU activation then processes $\mathrm{LN}_2(A)$, and its output is added to $A$ to obtain $H$. Within an expert, the same block processes each modality separately, so its attention weights depend only on that modality’s tokens. The intra expert then pools the encoded tokens as follows:

$$v_m = P_o(\mathrm{mean}(H_m)), \quad h = \mathrm{LN}(\mathrm{concat}(v_1, \ldots, v_5)). \quad (4)$$

For each modality $m$, the mean is taken over its four tokens, not across modalities. With the default dimensions, averaging gives a 128-dimensional vector, which $P_o$ projects to $F = 512$ features. The intra expert concatenates the five vectors in vessel, spectrum, position, sex, and age order and applies layer normalization to the full 5F-dimensional vector (2560 features by default). Thus, attention and pooling are computed within each modality, whereas the final normalization operates across the concatenated features.

Cross expert: To allow the relative contribution of the other modalities to depend on the target, the cross expert forms a single context sequence for each target modality $m$:

$$C_m = \mathrm{concat}(H_n : n \neq m),$$

$$U_m = H_m + \mathrm{MHA}_m(\mathrm{LN}_m(H_m), C_m, C_m). \quad (5)$$

The four target tokens query all 16 context tokens in one attention operation. Thus, tokens from different modalities compete within the same attention distribution. A shared feed-forward block applies a second residual update, $U_m + \mathrm{FFN}(\mathrm{LN}(U_m))$; pooling and concatenation then follow (4).

Route expert: In Stage 2 of Fig. 2, the route expert selects tokens within each modality and reconstructs a subset using context from all five modalities. Stage 1 projects each modality separately and reshapes its vector into four tokens. After within-modality self-attention, let $T_{ij}$ denote token $j$ of modality $i$. The Routing-Score Block applies the same layer normalization and affine head to all 20 tokens:

$$s_{ij} = w^T \mathrm{LN}(T_{ij}) + b. \quad (6a)$$

The scalar score depends on token content and guides selection for the classification task. During training, the Gumbel Binary Mask samples a discard-or-retain decision from logits $(-s_{ij}, s_{ij})$, using a gradient approximation [14] (default temperature 0.8). At evaluation, a nonnegative score selects the token. In either mode, if no token is selected in a modality, the highest-scoring token is retained. The resulting binary mask $m$ defines the selected-token branch:

$$T_{sel} = T \odot m. \quad (6b)$$

Here, $\odot$ applies each mask entry to the entire token vector. A separate reconstruction mask $r$ hides a random subset of the retained tokens:

$$r = m \odot B, \quad T_{mask} = T \odot (1 - r). \quad (6c)$$

The entries of $B$ are independent Bernoulli draws with configurable probability $p$ (default 0.35). Only positions with $r = 1$ are zeroed: tokens with $m = 0$ remain visible to the decoder even though they are excluded from pooling. The Cross-Modal Reconstruction Decoder [15] processes all 20 masked-input tokens as one sequence. A transformer encoder followed by a linear reconstruction head predicts $\hat{T}$, using visible tokens from the same or other modalities. In the full trainer, reconstruction masking remains stochastic at evaluation even though the retention rule is deterministic.

$$Z = T_{sel} + 0.1\,(\hat{T} \odot r). \quad (6d)$$

The two branches merge before pooling: the selected original tokens are preserved, and a scaled reconstruction is added only at hidden positions. Within each modality, the route expert averages $Z$ over positions with $m = 1$ and projects the mean. It then concatenates the five projected vectors and applies layer normalization as in (4) to obtain $h_{route}$. Unlike the intra expert and cross expert, which pool all tokens, the route expert thus pools selected tokens with a reconstruction contribution.

$$L_r = L_{re} + 0.1\,(\mathrm{mean}(m) - \rho)^2. \quad (6e)$$

$L_{re}$ is the mean squared error between reconstructed and original token coordinates at $r = 1$; it is zero if no position is masked. The second term encourages the batch-wide mean retention rate to approach $\rho$ (default 0.5), not a fixed quota per modality. During individual route expert training, the default objective is binary cross-entropy plus $0.2\ L_r$. AdamW updates the routing head, token encoder, decoder, and classifier by backpropagation. Classification supplies the task signal for selection, and reconstruction rewards prediction of hidden token values from context.

### *3) Stage 3: Evidential Representation (ER)*

In Stage 3 of Fig. 2, the intra expert, cross expert, and route expert each supply a 5F-dimensional feature vector $h_e$. The projection to common space block maps each vector to the same width F, allowing Stage 4 to combine corresponding coordinates. Each projection then feeds its own evidence head, which produces nonnegative support for the two classes using softplus [16]:

$$g_e = W_e h_e + a_e, \quad E_e = \text{softplus}(V_e g_e + c_e). \quad (7)$$

Here, $W_e$ and $a_e$ are the projection parameters, and $V_e$ and $c_e$ are the evidence-head parameters. The projected feature $g_e$ enters the multiplicative fusion branch, whereas $E_e$ supplies the evidence used to compute belief and uncertainty. The orthogonality term shown in Fig. 2 is a training regularizer on the projection weights to penalize squared cosine similarity between flattened weight matrices.

$$S_e = 2 + E_{e0} + E_{e1}, \quad b_e c = E_e c/S_e, \quad u_e = 2/S_e. \quad (8)$$

Here, $E_{e0}$ and $E_{e1}$ are the evidence for classes 0 and 1. The two class beliefs $b_e c$ and the uncommitted mass $u_e$ sum to one. When both evidence values are small, $u_e$ is large, indicating limited support for assigning the record to either class. This distinguishes weak evidence from strong but opposing class support across experts. The conflict proxy in Fig. 2, inspired by Dempster–Shafer theory (DST), is computed as follows [17]:

$$q_c = \prod_e (b_{e,c} + u_e),$$

$$k = \text{clip}(1 - q_0 - q_1 + \prod_e u_e, 0, 1). \quad (9)$$

The products are taken over the three experts. Each $qc$ is the mass compatible with class c, including the case in which all experts leave their mass uncommitted. Because that case occurs in both $q_0$ and $q_1$, its product is subtracted once when computing nonconflicting mass. Equation (9) takes the complement and clips it to [0, 1]. Stage 4 compares the resulting score k with the fusion threshold $\tau$.

### *4) Stage 4: Dynamic Fusion (DF)*

The conflict gate in Stage 4 of Fig. 2 compares the record-specific conflict score k from (9) with a fixed fusion threshold $\tau$. It selects how to combine the three experts. For $k < \tau$, the low-conflict branch uses uncertainty-adjusted probability aggregation:

$$p_{\text{easy}} = (1/3) \Sigma_e (b_{e,1} + u_e/2), \quad k < \tau. \quad (10)$$

Each expert assigns half of its uncommitted mass $u_e$ to the positive class. Thus, an expert with little class evidence contributes a probability near 0.5. The three adjusted probabilities are averaged with equal weights; uncertainty adjusts each probability. For $k \geq \tau$, the high-conflict branch instead uses multiplicative feature fusion (MFB):

$$z = g_1 \odot g_2 \odot g_3,$$

$$v = \text{sign}(z) \odot \sqrt{(|z| + \varepsilon)},$$

$$\ell = w^T [v/\max(\|v\|_2, \varepsilon)] + b, \quad k \geq \tau. \quad (11)$$

Here, $\odot$ denotes elementwise multiplication of the Stage 3 projections from the intra expert, cross expert, and route expert. The product captures interactions among corresponding coordinates. The signed square root compresses large magnitudes, and $L_2$ normalization controls the overall scale ($\varepsilon = 10^{-12}$). The affine classifier produces the logit $\ell$, whose sigmoid gives the high-conflict score $p_{har}d$. The selected branch supplies the final positive-class score for the vessel record.

### *5) Experimental Setup and Statistical Analysis*

The trainer initializes a new TED-Fuse model for each fold. The intra expert, cross expert, and route expert are frozen at initialization and kept in evaluation mode during both fusion training and validation. The training loss with default coefficients is

$$L = \text{BCEWithLogits}(\ell, y) + 0.1\, L\perp \quad (12)$$

The binary cross-entropy term compares the selected logit with the binary label. $L\perp$ sums the squared cosine similarities between the flattened fusion projection weight matrices.

Paired images are converted to RGB and resized to 224 × 224 pixels by bilinear interpolation. During training, both images receive the same horizontal flip (probability 0.5), rotation (uniformly sampled within ±10°), and integer translations of up to 5% of image width or height. Validation uses no random augmentation. RGB intensities are scaled to [0, 1] and normalized using channel means (0.485, 0.456, 0.406) and standard deviations (0.229, 0.224, 0.225). Age statistics and the sex vocabulary are estimated on the training partition only. Position is encoded as CCA, BIF, ICA, or ECA.

The optimizations are AdamW, batch size 16, weight decay $10^{-4}$, and 150 epochs. Five epochs of linear warm-up reach $10^{-3}$, followed by cosine decay to $10^{-6}$. Nonfinite gradient entries are replaced before clipping the global gradient norm to 5. Trainable parameters are checked for nonfinite entries after each optimizer step. The default seed is 42, with four data-loader workers and shuffling only for training.

For each fold, the model checkpoint associated with the best validation accuracy was used to derive fold-level predictions. Accuracy, sensitivity, specificity, precision, F1 score, and AUC were summarized as mean ± SD across folds. Two-sided 95% confidence intervals for mean accuracy and mean AUC were calculated across the five folds using Student’s t distribution with four degrees of freedom. For each of the six metrics, two-sided paired t-tests were applied. The comparisons were the intra expert versus each single-modality baseline and TED-Fuse versus each individual expert.

## IV. RESULTS

Table I shows the single-modality baselines. Spectrum-only modeling was the strongest unimodal, reaching an AUC of 0.9096 ± 0.0126. Table II compares five-modality fusion and DST ablation. The intra expert attained 0.9138 ± 0.0171 accuracy and 0.9636 ± 0.0114 AUC, while the route expert attained 0.9125 ± 0.0114 accuracy and 0.9627 ± 0.0098 AUC. The three-expert DST model achieved the strongest result: 0.9495 ± 0.0145 accuracy (95% CI: 0.9315–0.9675), 0.9716 ±

0.0111 sensitivity, 0.9275 ± 0.0309 specificity, and 0.9786 ± 0.0089 AUC (95% CI: 0.9676–0.9897). The result also exceeded all pairwise DST variants, supporting the complementarity of the representations from the intra expert, the cross expert, and the route expert.

Table III reports two-sided paired t-tests for the intra expert and each single-modality baseline. All the metrics are statistically significant.

Table IV compares TED-Fuse (3-DST, $\tau = 0.0$) with its three constituent experts: the intra expert, the cross expert, and the route expert using two-sided t-tests. For the intra expert, the cross expert, and the route expert, respectively, the accuracy comparisons yielded $p < 0.001$, $p = 0.001$, and $p = 0.007$; AUC comparisons yielded $p = 0.008$, $p = 0.010$, and $p = 0.016$. Sensitivity comparisons yielded $p = 0.012$, $p < 0.001$, and $p = 0.006$, whereas specificity $p$-values remained above the 0.05 level ($p = 0.109$, $p = 0.247$, and $p = 0.314$). Precision $p$-values likewise remained above this level ($p = 0.063$, $p = 0.162$, and $p = 0.208$); F1 comparisons yielded $p < 0.001$, $p < 0.001$, and $p = 0.005$. Fig. 3 shows the ROC curves of single-modality baselines, two-expert DST, and TED-Fuse model.

The tau sweep in Table V shows that $\tau = 0.0$ yielded the best accuracy and AUC. Increasing $\tau$ progressively reduced accuracy, reaching 0.9051 at $\tau = 1.0$. Training time and inference time remained broadly stable across tested tau values. This pattern suggests that, for the present dataset, assigning more vessel records to the high-capacity conflict-sensitive branch was beneficial.

Fig. 4 presents three selected cases where one constituent expert misclassified the case, whereas TED-Fuse model classified correctly.

**TABLE I. Single-modality performance across the five-fold cross validation (Mean ± SD and 95% CI).**

| Method | Accuracy | Accuracy 95% CI | Sensitivity | Specificity | AUC | AUC 95% CI |
|---|---|---|---|---|---|---|
| Age only | 0.5966 ± 0.0377 | [0.5498, 0.6435] | 0.8568 ± 0.0226 | 0.3383 ± 0.0679 | 0.5488 ± 0.0740 | [0.4569, 0.6406] |
| Sex only | 0.5387 ± 0.0428 | [0.4856, 0.5918] | 0.6473 ± 0.0629 | 0.4309 ± 0.0546 | 0.5391 ± 0.0428 | [0.4859, 0.5922] |
| Position only | 0.5374 ± 0.0123 | [0.5221, 0.5526] | 0.6027 ± 0.1003 | 0.4725 ± 0.1229 | 0.5414 ± 0.0126 | [0.5257, 0.5571] |
| Vessel only | 0.6949 ± 0.0103 | [0.6822, 0.7077] | 0.7054 ± 0.1207 | 0.6846 ± 0.1106 | 0.7243 ± 0.0234 | [0.6952, 0.7534] |
| Spectrum only | 0.8471 ± 0.0136 | [0.8303, 0.8640] | 0.8378 ± 0.0321 | 0.8564 ± 0.0407 | 0.9096 ± 0.0126 | [0.8939, 0.9252] |

**TABLE II. Five-modality fusion and DST ablation results across the five-fold cross validation (Mean ± SD and 95% CI).**

| Method | Accuracy | Acc. 95% CI | Sensitivity | Specificity | Precision | F1 | AUC | AUC 95% CI |
|---|---|---|---|---|---|---|---|---|
| Intra expert | 0.9138 ± 0.0171 | [0.8926, 0.9350] | 0.9243 ± 0.0154 | 0.9034 ± 0.0381 | 0.9059 ± 0.0329 | 0.9146 ± 0.0154 | 0.9636 ± 0.0114 | [0.9495, 0.9777] |
| Cross expert | 0.8997 ± 0.0172 | [0.8783, 0.9211] | 0.8959 ± 0.0200 | 0.9034 ± 0.0436 | 0.9038 ± 0.0378 | 0.8992 ± 0.0150 | 0.9490 ± 0.0161 | [0.9291, 0.9690] |
| Route expert | 0.9125 ± 0.0114 | [0.8983, 0.9266] | 0.9176 ± 0.0121 | 0.9074 ± 0.0244 | 0.9082 ± 0.0217 | 0.9127 ± 0.0106 | 0.9627 ± 0.0098 | [0.9505, 0.9749] |
| Pair DST (intra expert + cross expert) | 0.9394 ± 0.0137 | [0.9224, 0.9564] | 0.9432 ± 0.0163 | 0.9356 ± 0.0175 | 0.9358 ± 0.0168 | 0.9394 ± 0.0136 | 0.9737 ± 0.0101 | [0.9611, 0.9863] |
| Pair DST (intra expert + route expert) | 0.9387 ± 0.0213 | [0.9122, 0.9652] | 0.9581 ± 0.0231 | 0.9195 ± 0.0332 | 0.9227 ± 0.0311 | 0.9398 ± 0.0207 | 0.9726 ± 0.0103 | [0.9598, 0.9854] |
| Pair DST (cross expert + route expert) | 0.9448 ± 0.0157 | [0.9253, 0.9643] | 0.9635 ± 0.0113 | 0.9262 ± 0.0325 | 0.9292 ± 0.0281 | 0.9458 ± 0.0145 | 0.9753 ± 0.0083 | [0.9650, 0.9856] |
| TED-Fuse (3-DST) | 0.9495 ± 0.0145 | [0.9315, 0.9675] | 0.9716 ± 0.0111 | 0.9275 ± 0.0309 | 0.9309 ± 0.0269 | 0.9506 ± 0.0134 | 0.9786 ± 0.0089 | [0.9676, 0.9897] |

**TABLE III. Comparisons between the intra expert and each single-modality baseline with two-sided t-test**

| Comparator | $p$ (Accuracy) | $p$ (Sensitivity) | $p$ (Specificity) | $p$ (Precision) | $p$ (F1) | $p$ (AUC) |
|---|---|---|---|---|---|---|
| Age only | <0.001 | <0.001 | <0.001 | <0.001 | <0.001 | <0.001 |
| Sex only | <0.001 | <0.001 | <0.001 | <0.001 | <0.001 | <0.001 |
| Position only | <0.001 | 0.002 | 0.002 | <0.001 | <0.001 | <0.001 |
| Vessel only | <0.001 | 0.011 | 0.011 | <0.001 | <0.001 | <0.001 |
| Spectrum only | <0.001 | 0.002 | 0.006 | 0.002 | <0.001 | <0.001 |

**TABLE IV. Comparisons between TED-Fuse and the intra expert, the cross expert, and the route expert with two-sided t-test**

| Comparator | $p$ (Accuracy) | $p$ (Sensitivity) | $p$ (Specificity) | $p$ (Precision) | $p$ (F1) | $p$ (AUC) |
|---|---|---|---|---|---|---|
| intra expert | <0.001 | 0.012 | 0.109 | 0.063 | <0.001 | 0.008 |
| cross expert | 0.001 | <0.001 | 0.247 | 0.162 | <0.001 | 0.010 |
| route expert | 0.007 | 0.006 | 0.314 | 0.208 | 0.005 | 0.016 |

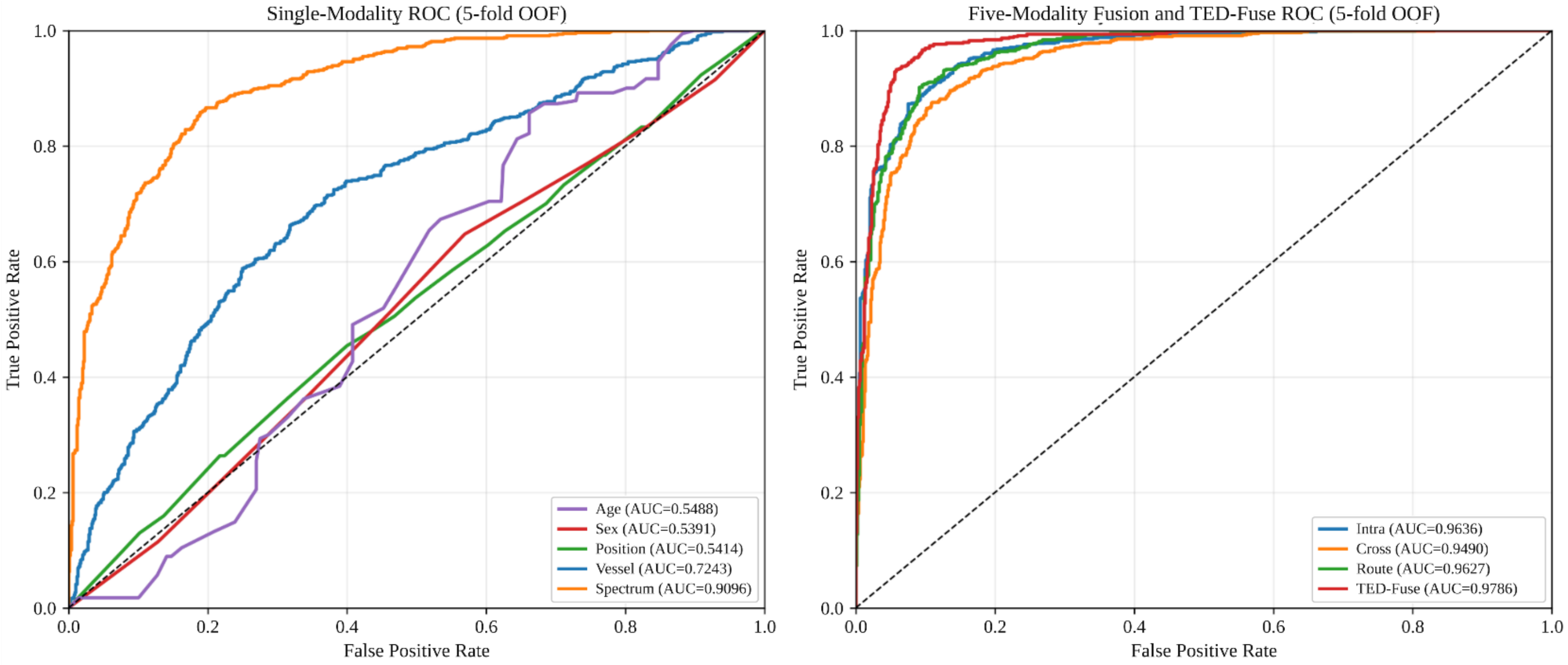

**Fig. 3.** ROC curves. Left: single-modality baselines. Right: the intra expert, cross expert, route expert, and TED-Fuse model.

**TABLE V.** DST K-gate threshold analysis

| $\tau$ | Accuracy | AUC |
| --- | --- | --- |
| 0.0 | 0.9495 | 0.9786 |
| 0.1 | 0.9468 | 0.9725 |
| 0.2 | 0.9448 | 0.9714 |
| 0.3 | 0.9401 | 0.9712 |
| 0.4 | 0.9380 | 0.9700 |
| 0.5 | 0.9374 | 0.9695 |
| 0.8 | 0.9286 | 0.9655 |
| 1.0 | 0.9051 | 0.9537 |

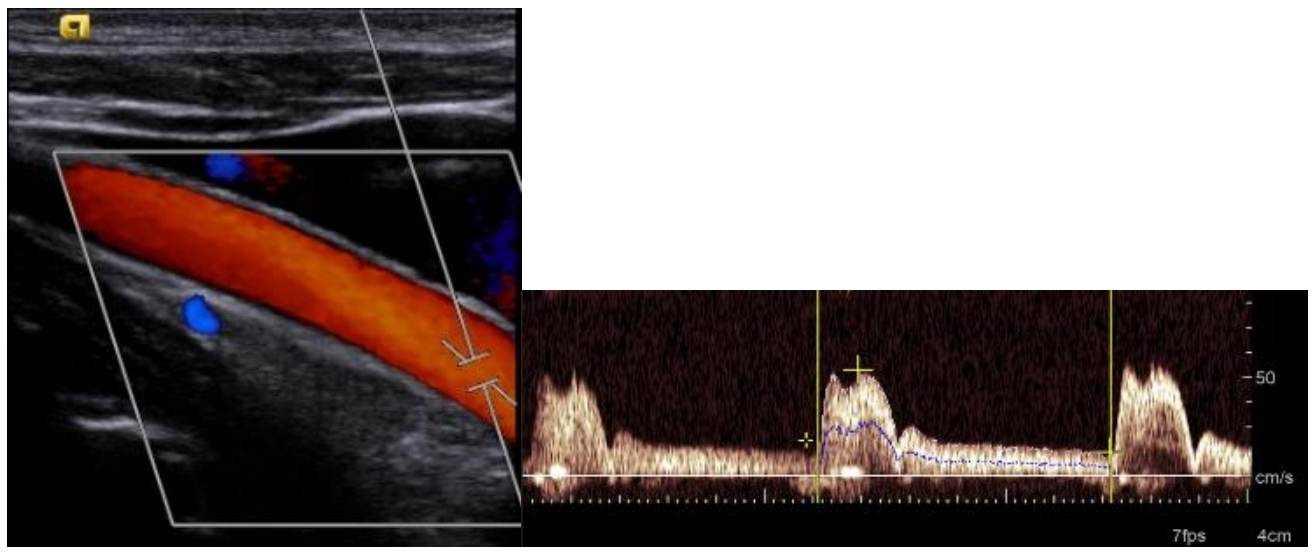

(a)

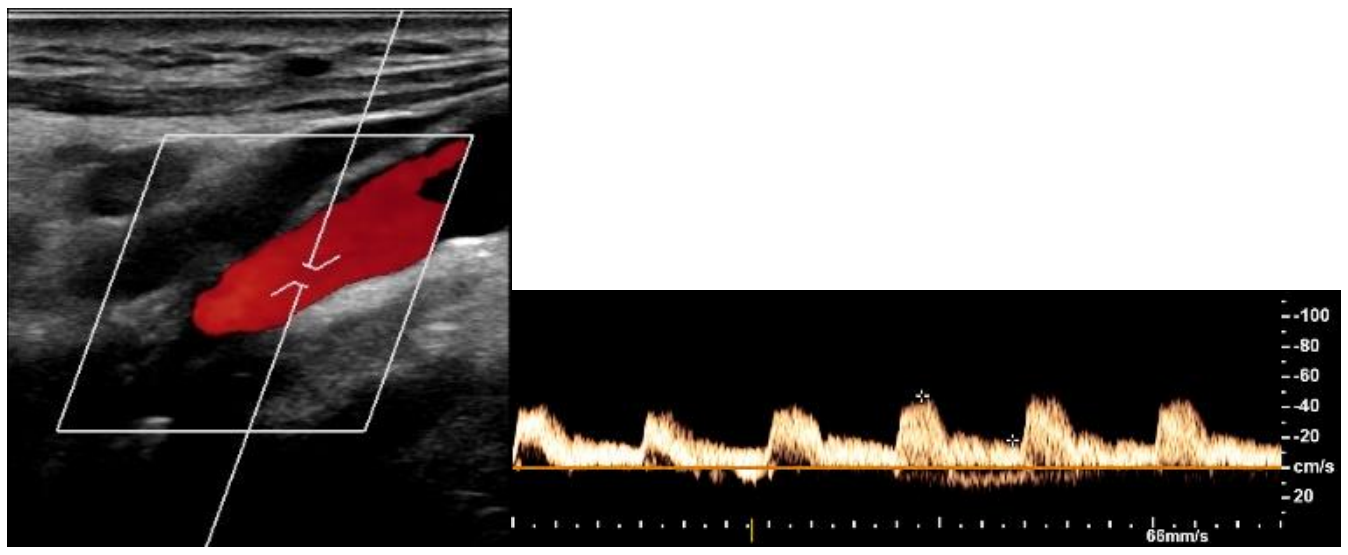

(b)

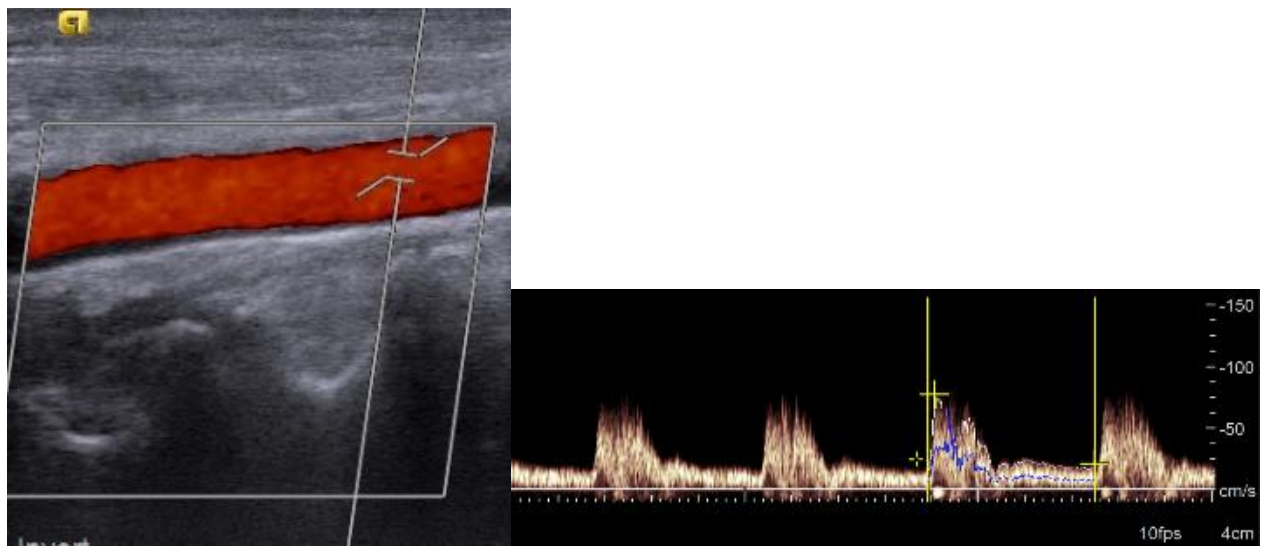

(c)

**Fig. 4.** Three examples in which an individual expert was wrong but TED-Fuse was correct. (a) Intra expert error: a negative right CCA from a 58-year-old male. Intra incorrectly predicted positive (0.9890), while TED-Fuse correctly predicted negative (0.0730). (b) Cross expert error: a positive left ICA from a 75-year-old female. Cross incorrectly predicted negative (0.0002), while TED-Fuse correctly predicted positive (0.8947). (c) Route expert error: a positive right CCA from a 77-year-old female. Route incorrectly predicted negative (0.0008), while TED-Fuse correctly predicted positive (0.5868).

.

## V. DISCUSSION

The principal finding is that the three-expert evidence-aware fusion configuration improves over both single-expert and pairwise-expert alternatives for vessel-level risk assessment. Spectrum-only performance indicates that Doppler spectral information carries substantial discriminative signal, but the increase from 0.8471 accuracy for spectrum-only to 0.9495 for three-expert DST suggests the value of combining complementary structural, anatomical, and demographic information. The paired DST ablation further suggests that no two-expert subset fully replaces the joint representation of the intra expert, the cross expert, and the route expert. The fusion threshold $\tau$ specifies the level of inter-expert conflict at which probability averaging is replaced by multiplicative feature fusion. Thus, $\tau$ defines a configurable fusion policy and enables comparison with the always-MFB configuration.

The proposed framework has a clinically interpretable rationale. Within-modality attention in the intra expert is appropriate when each modality contains coherent and reliable internal evidence. Cross attention is useful when the meaning of one modality depends on another, such as relating spectral patterns to vascular morphology and anatomical site. Routing with reconstruction promotes robustness when only a subset of tokens is informative. Evidential conflict modeling then converts disagreement among these perspectives into a decision variable rather than treating it as noise.

The methodological distinction of TED-Fuse is not simply the inclusion of additional inputs, but the explicit separation of complementary representation learning from expert-level fusion. Li et al. [4], Guarrasi et al. [5], and Jia et al. [6] motivate combining ultrasound information with clinical variables through multimodal prediction, ensemble modeling, or knowledge distillation. Building on this rationale, TED-Fuse organizes paired vessel morphology, spectral Doppler appearance, anatomical position, sex, and age into a common token framework and represents each record through three distinct interaction patterns: within-modality attention, cross-modality attention, and selective token pooling. This design preserves alternative views of the same five inputs rather than relying on a single fused representation. The single-expert and pairwise-expert comparisons provide internal empirical support for evaluating these perspectives jointly.

A second innovation is the separation of evidence assessment from the operation used to combine expert features. The contribution is the task-specific architectural integration. Whereas the previous evidential segmentation work [11] motivates modeling uncertainty and modality reliability, TED-Fuse uses disagreement among representation experts to define a choice between probability averaging and multiplicative feature fusion. Projection-subspace regularization further constrains the common-space mappings before multiplicative interaction. These components yield a configurable fusion framework for vessel-record risk assessment.

A potential clinical role for TED-Fuse is clinician-supervised second-reader support during carotid ultrasound reporting. A future implementation could retrieve paired vessel and spectral Doppler images from the examination archive, associate them with the examined arterial segment and verified demographic information, and present a vessel-record score alongside the source images for clinician review. Compared with multimodal approaches that require additional clinical risk-factor information, such as hypertension status, TED-Fuse uses paired ultrasound images, the examined arterial segment, sex, and age, information obtainable from the ultrasound examination and basic patient records. It therefore does not require a separate risk-factor data collection step for model input. This input design could facilitate integration into ultrasound reporting and extend the potential clinical value of the examination by combining morphological and hemodynamic information with readily available anatomical and demographic context for vessel-record risk assessment.

This study has three main limitations. First, the available dataset is limited in size and diversity, and no independent external cohort was evaluated. It therefore remains uncertain whether TED-Fuse can maintain its performance across hospitals, ultrasound devices, operators, and patient populations. Future work should expand the dataset and conduct patient-separated, multicenter external validation using different ultrasound devices and prespecified evaluation protocols.

Second, the practical benefits of TED-Fuse-assisted interpretation have not been established. Future clinician reader studies should compare unaided interpretation with TED-Fuse-assisted interpretation on the same cases, assessing reading time, diagnostic accuracy, and workload. Such evaluation is needed to determine whether readily available inputs translate into measurable improvements in clinical workflow and decision support, consistent with TRIPOD+AI and CLAIM 2024 guidance [18], [19].

Third, technical generalizability under heterogeneous data sources and distribution shifts requires further validation. Future work could investigate whether calibrated uncertainty estimates help identify unreliable predictions and guide when adaptation or clinician review is appropriate. Test-time adaptation (TTA) could also be explored for lightweight adjustment of a restricted subset of model parameters to incoming target-domain data while retaining the main pretrained representation.

## VI. CONCLUSION

TED-Fuse provides a conflict-aware multimodal framework for vessel-level carotid ultrasound risk stratification. By combining intra-modal structure, cross-modal interaction, routing-based reconstruction, and evidential fusion, the proposed three-expert DST model achieved the best result in the five-fold validation. Accuracy and AUC reached 0.9495 and 0.9786, respectively, compared with 0.9138 and 0.9636 for the strongest single expert (intra; $p < 0.001$ and $p = 0.008$, respectively), and 0.9448 and 0.9753 for the strongest pair (cross–route). By integrating readily available clinical data, TED-Fuse provides the rich information available to support clinical evaluation.